\documentclass[fleqn,10pt]{article}
\usepackage[utf8]{inputenc}
\usepackage[T1]{fontenc}
\usepackage[english]{babel}
\usepackage[left=2cm,right=2cm,top=2.25cm,bottom=2.25cm,headheight=12pt,letterpaper]{geometry}
\usepackage{microtype}
\usepackage{amsmath,amsfonts,amssymb,bm}
\usepackage{mathptmx}
\usepackage{helvet}
\usepackage{courier}
\usepackage{array}
\usepackage{enumitem}
\usepackage{placeins}
\usepackage{booktabs}
\usepackage{xspace}
\usepackage{graphicx,xcolor}
\usepackage{siunitx}
\usepackage{csquotes}
\usepackage{authblk}
\usepackage[labelfont={bf,sf},labelsep=period,justification=raggedright]{caption}
\usepackage{fancyhdr}
\usepackage{lastpage}
\usepackage[explicit]{titlesec}
\usepackage[colorlinks=true,allcolors=blue]{hyperref}
\usepackage[backend=biber,style=numeric-comp,sorting=none,maxbibnames=99,giveninits=true]{biblatex}
\definecolor{color1}{RGB}{0,0,0}
\renewcommand\Affilfont{\fontsize{9}{12}\usefont{OT1}{phv}{m}{n}}
\titleformat{\section}{\color{color1}\large\sffamily\bfseries}{\thesection}{0.5em}{#1}
\titleformat{name=\section,numberless}{\color{color1}\large\sffamily\bfseries}{}{0em}{#1}
\titleformat{\subsection}{\sffamily\bfseries}{\thesubsection}{0.5em}{#1}
\titleformat{\subsubsection}{\sffamily\small\bfseries\itshape}{\thesubsubsection}{0.5em}{#1}
\titleformat{\paragraph}[runin]{\sffamily\small\bfseries}{}{0em}{#1}
\titlespacing*{\section}{0pc}{3ex plus 4pt minus 3pt}{5pt}
\titlespacing*{\subsection}{0pc}{2.5ex plus 3pt minus 2pt}{0pt}
\titlespacing*{\subsubsection}{0pc}{2ex plus 2.5pt minus 1.5pt}{0pt}
\titlespacing*{\paragraph}{0pc}{1.5ex plus 2pt minus 1pt}{10pt}

\makeatletter
\renewcommand{\@maketitle}{%
  \thispagestyle{empty}%
  \vskip-36pt%
  {\raggedright\sffamily\bfseries\fontsize{20}{25}\selectfont\@title\par}%
  \vskip10pt%
  {\raggedright\sffamily\fontsize{12}{16}\selectfont\@author\\\Affilfont\authoremails\par}%
  \vskip18pt%
}
\makeatother

\renewenvironment{abstract}
  {\par\noindent{\large\sffamily\bfseries ABSTRACT}\par\vskip8pt\sffamily\small\noindent}
  {\par\vskip20pt}

\setlist{nosep,leftmargin=*}
\newcommand{\CI}{95\% confidence interval}
\newcommand{\OSM}{OpenStreetMap\xspace}

\title{Geofence expansion and uneven spatial inclusion in commercial Level 4 robotaxi deployment}
\hypersetup{pdfauthor={Xiaodong Zhao, Xiao Wen, Ziyuan Pu}}
\author[1]{Xiaodong Zhao}
\author[2,*]{Xiao Wen}
\author[1,*]{Ziyuan Pu}
\affil[1]{School of Transportation, Southeast University, Nanjing, China}
\affil[2]{Department of Civil and Environmental Engineering, The Hong Kong University of Science and Technology, Hong Kong, China}
\affil[*]{Correspondence to Xiao Wen and Ziyuan Pu}
\newcommand{\authoremails}{%
  \href{mailto:xdzhao@seu.edu.cn}{xdzhao@seu.edu.cn} (X.Z.)\quad
  \href{mailto:cexwen@ust.hk}{cexwen@ust.hk} (X.W.)\quad
  \href{mailto:ziyuanpu@seu.edu.cn}{ziyuanpu@seu.edu.cn} (Z.P.)}
\date{}

\begin{document}
\flushbottom
\maketitle
\thispagestyle{empty}

\begin{abstract}
Commercial Level 4 robotaxi deployment relies on geofences that specify where mapped service eligibility applies, but larger territories need not distribute eligibility more evenly. We reconstructed 29 documented geofence snapshots from six operators in 11 US cities and linked them to Census urban land, tract population, income, minority share and OpenStreetMap accessibility. Urban coverage ranged from 1.5\% to 30.2\%, while potentially covered population ranged from 53,344 to 1,296,235. Larger geofences were associated with greater aggregate exposure, but not with consistent convergence in community composition or coverage gaps. Across 15 boundary changes in four cities, income, minority-share and accessibility results differed in direction. All three accessibility outcomes occupied the lower boundary of 15,000 topology-aware spatial alternatives matched on added and lost area. These findings distinguish territorial growth from spatial inclusion while remaining limited to mapped eligibility rather than realized service or operator intent.
\end{abstract}

Digital systems increasingly organize access to urban opportunities. Public infrastructure usually makes its service geography visible through routes, facilities or administrative districts, whereas platform-mediated services can define eligibility through software-controlled boundaries that change without new physical construction. This distinction is consequential for commercially oriented Level 4 automated-driving systems, whose operation is bounded by an operational design domain and whose public-facing robotaxi services commonly represent geographic availability through a geofence \cite{nhtsa2017ads}. A geofence does not describe vehicle supply, waiting time, price or trip completion, but it establishes the mapped territory within which those outcomes can occur.

This setting raises a specific scientific question: when the documented geofences associated with commercial Level 4 robotaxi deployment become larger, is the additional mapped eligibility distributed more evenly across urban populations and places? Two empirical patterns are plausible. Diffusion could be accompanied by the progressive inclusion of communities that were previously less covered, producing convergence in community composition and within-city coverage gaps. Alternatively, new boundaries could remain associated with city-specific geography and deployment conditions, so aggregate reach increases while spatial inclusion remains heterogeneous. Distinguishing these patterns requires more than service area or potentially covered population because both can rise without a corresponding reduction in within-city disparities.

Existing research does not yet resolve this distinction. Geofencing is recognized as a material design choice in shared autonomous-vehicle studies, and service-area identification has been formulated as a robotaxi planning problem \cite{gurumurthy2021geofencing,li2025robotaxi}. Research on automated vehicles and ride-hailing has also documented unequal accessibility benefits and spatial differences in service provision \cite{nahmiasbiran2021avs,shokoohyar2020uber,schlenther2022equity,cobb2024ridehailing}. However, most empirical work examines trips, demand or vehicle supply, while many robotaxi studies analyse simulated networks. Publicly documented geofence revisions have rarely been treated as repeated spatial allocation observations. Urban scaling and mobility research further cautions that aggregate quantities can vary with system size while within-city distributions remain sensitive to urban definitions, spatial structure and local dynamics \cite{bettencourt2007growth,bettencourt2013origins,arcaute2015cities,li2017spatial,depersin2018dynamics,brockmann2006travel,song2010mobility,gallotti2016walkers,yao2016taxi,ferreira2018mobility,schlapfer2021visitation,boucherie2025geography,zhong2025mobility}. The unresolved gap is therefore a measurement problem: territorial scale, population composition, marginal boundary change and spatial concentration have not been jointly separated for observed robotaxi geofences.

We assembled 29 deduplicated geofence snapshots from six operators and 14 city--operator records between 2017 and 2026. The archive spans public service, limited-access, announced and testing stages within commercially oriented Level 4 deployment; it does not assume that every snapshot represented an unsupervised service open to all riders. One designated snapshot in each of 11 US cities supports an asynchronous structural comparison, and 15 operator-consistent adjacent changes in Austin, Los Angeles, Phoenix and San Francisco support longitudinal description. We intersected each boundary with Census urban land and tract-level population, median household income, minority share and an \OSM-based accessibility measure. The analysis separated aggregate exposure from community composition, adjusted city profiles for service area, distinguished newly covered populations from whole-city gap changes, measured concentration and compared observed changes with topology-aware spatial alternatives matched on gross added and lost area.

This design makes private digital boundaries auditable as urban allocation devices. It tests whether mapped territorial growth and spatial inclusion coincide rather than presuming that one represents the other. The contribution is descriptive rather than causal: it identifies associations and departures from a specified spatial benchmark, not operator motives or the effects of demographic characteristics on boundary decisions. The same distinction is relevant to other platform services in which a mutable digital rule determines where urban residents are eligible to participate.

\section*{Results}

\subsection*{Documented geofences defined heterogeneous eligibility landscapes}

We first quantified mapped eligibility as the share of each tract's Census urban land intersecting a documented boundary,
\begin{equation}
c_{ijt}=\frac{\operatorname{Area}(U_{ij}\cap B_{jt})}{\operatorname{Area}(U_{ij})},
\qquad 0\le c_{ijt}\le1,
\label{eq:coverage}
\end{equation}
where \(U_{ij}\) is urban land in tract \(i\) of city \(j\), and \(B_{jt}\) is the geofence at snapshot \(t\). This continuous measure retained partial intersections; population-weighted coverage remained an areal-interpolation estimate rather than an observed rider count.

\begin{figure}[htbp]
\centering
\includegraphics[width=\linewidth,height=0.72\textheight,keepaspectratio]{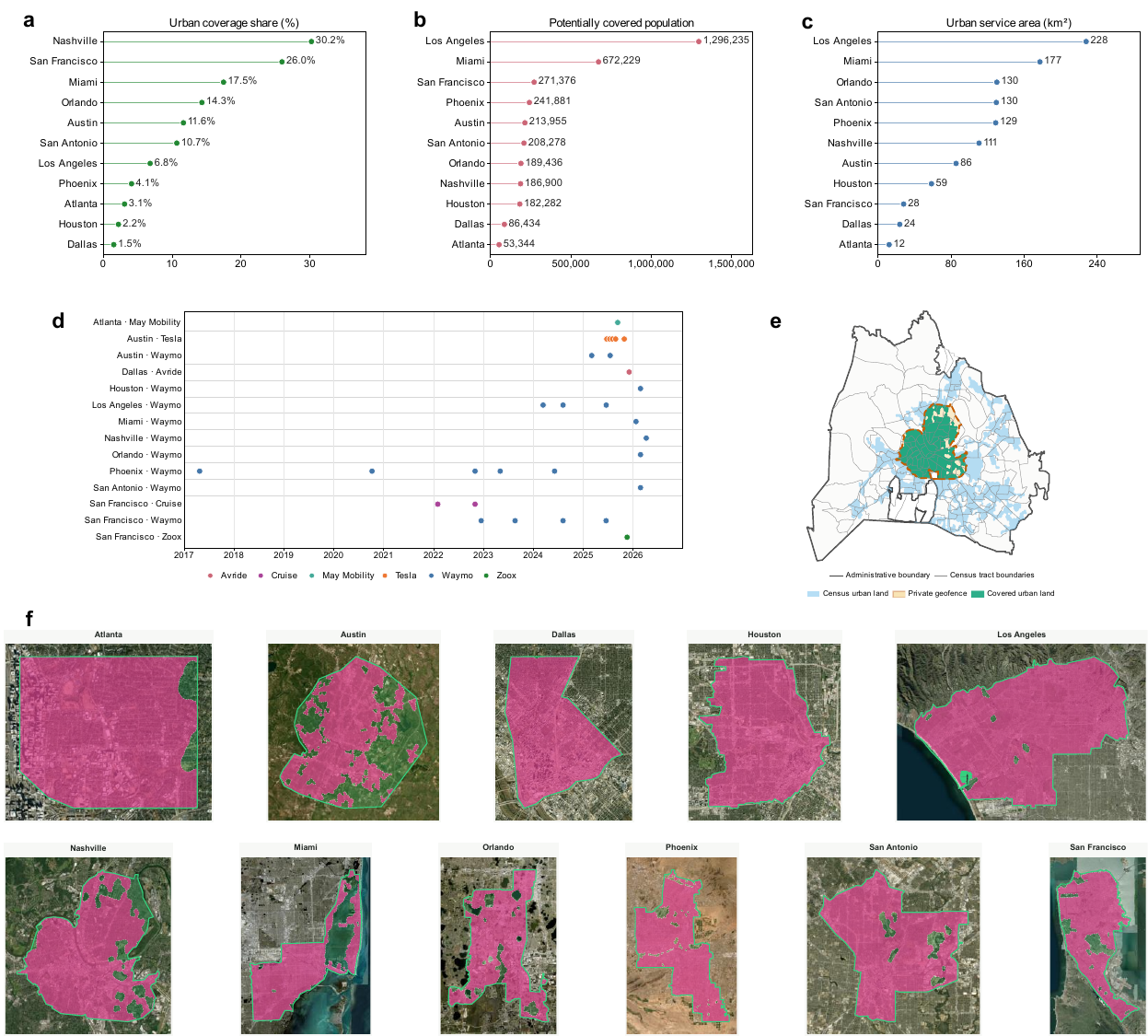}
\caption{\textbf{Documented geofences define heterogeneous urban eligibility landscapes.} \textbf{a--c}, Urban coverage share, potentially covered population and urban service area for the 11 designated structural snapshots. \textbf{d}, City--operator snapshot matrix. Blank cells denote missing collected snapshots rather than an absence of operation. \textbf{e}, Nashville example linking the study area, Census urban land, tract geometry and geofence to covered urban land. \textbf{f}, Harmonized maps of the 11 designated footprints. Quantities describe mapped eligibility rather than realized service.}
\label{fig:eligibility}
\end{figure}

The 11 designated snapshots differed across all three scale measures (Fig.~\ref{fig:eligibility}a--c). Urban-land coverage ranged from 1.5\% in Dallas to 30.2\% in Nashville, a 20-fold range that indicates substantial variation relative to each city's urban denominator. Potentially covered population ranged from 53,344 in Atlanta to 1,296,235 in Los Angeles. Service area ranged from 12.3~km$^2$ in Atlanta to 227.9~km$^2$ in Los Angeles. The three rankings were not interchangeable. Los Angeles had the largest area and population estimate but covered 6.8\% of its urban land, whereas Nashville covered 110.7~km$^2$ and approximately 186,900 people but had the highest denominator-relative share. San Francisco covered only 28.2~km$^2$, yet its 26.0\% urban share ranked second and corresponded to approximately 271,376 potentially covered residents. These contrasts indicate that absolute area, population exposure and denominator-relative reach describe different properties of a geofence.

The archive matrix contained 29 deduplicated snapshots, 14 city--operator records and six operators (Fig.~\ref{fig:eligibility}d). Repeat observations occurred in Austin, Los Angeles, Phoenix and San Francisco, while the remaining cities contributed one structural snapshot. Blank periods indicate an uncollected boundary rather than absence of operation. The Nashville overlay and the harmonized city maps further showed differences in boundary shape, fragmentation and position within urban land (Fig.~\ref{fig:eligibility}e,f). These differences motivated scale adjustment and a spatial benchmark because equal added area can intersect dense, sparse, central or peripheral tracts; the mapped shapes alone do not identify unequal treatment or operator intent.

\FloatBarrier

\subsection*{Larger geofences were associated with exposure but not common convergence}

\begin{figure}[htbp]
\centering
\includegraphics[width=\linewidth,height=0.72\textheight,keepaspectratio]{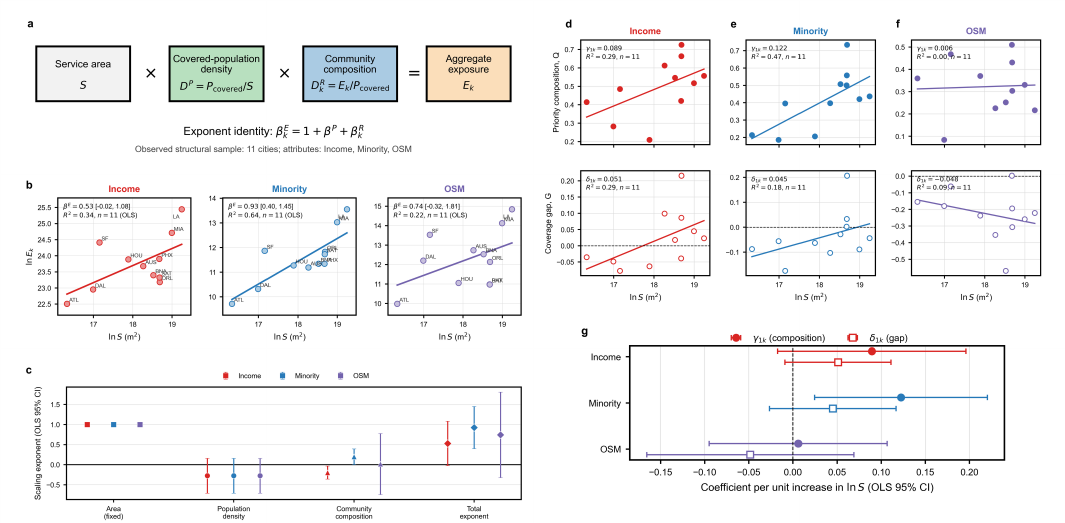}
\caption{\textbf{Larger geofences were associated with aggregate exposure but not common convergence.} \textbf{a}, Accounting identity separating service area, covered-population density and community composition. \textbf{b}, Cross-city aggregate-exposure scaling for income, minority share and \OSM accessibility. \textbf{c}, Decomposition of each exponent. \textbf{d--f}, Priority-oriented composition \(Q\) and priority--reference coverage gap \(G\) against log service area. \textbf{g}, OLS slopes and 95\% confidence intervals. Each model uses one designated snapshot in each of 11 cities.}
\label{fig:scaling}
\end{figure}

Figure~\ref{fig:scaling}a separates aggregate exposure \(E_k\) into service area \(S\), covered-population density \(D^P\) and covered-community composition \(D^R_k\):
\begin{equation}
E_{jk}=S_jD^P_jD^R_{jk}.
\label{eq:identity}
\end{equation}
The identity prevents a larger attribute-weighted population total from being interpreted automatically as compositional change. Income exposure used population weights because covered household counts were unavailable; it therefore represents exposure to tract median household income, not a household-weighted income total.

Across the 11 asynchronous snapshots, log aggregate exposure was positively associated with log service area for all three attributes (Fig.~\ref{fig:scaling}b). The estimated exponent was 0.530 for income (\CI, \(-0.024\) to 1.084), 0.925 for minority share (0.401 to 1.450) and 0.742 for \OSM accessibility (\(-0.323\) to 1.807). The minority-share interval excluded zero, whereas the income and \OSM intervals were wide and included zero. These coefficients describe cross-city covariation, not within-city effects of expansion.

The decomposition in Fig.~\ref{fig:scaling}c clarifies why aggregate and compositional results differed. Covered-population density had a negative association with area, with \(\beta^P=-0.275\) (\CI, \(-0.709\) to 0.159). The community-composition exponent was \(-0.195\) for income (\(-0.358\) to \(-0.032\)), 0.201 for minority share (0.005 to 0.396) and 0.017 for \OSM accessibility (\(-0.740\) to 0.775). Thus, the larger observed geofences tended to intersect lower-density urban land. They were also associated with lower population-weighted tract income and higher minority share, while the \OSM composition association was weakly estimated.

We next tested whether priority-oriented composition \(Q\) and the priority--reference coverage gap \(G\) varied with service area (Fig.~\ref{fig:scaling}d--f). Priority directions were pre-specified as lower income, higher minority share and lower \OSM accessibility. The slope for \(Q\) was 0.089 for income (\CI, \(-0.017\) to 0.196), 0.122 for minority share (0.024 to 0.220) and 0.006 for \OSM accessibility (\(-0.095\) to 0.107). Only the minority-share interval excluded zero. Coverage-gap slopes were 0.051 for income (\(-0.009\) to 0.111), 0.045 for minority share (\(-0.026\) to 0.117) and \(-0.048\) for \OSM accessibility (\(-0.166\) to 0.069; Fig.~\ref{fig:scaling}g); all three intervals included zero. Larger observed geofences were therefore associated with higher aggregate exposure, but the data did not indicate a common cross-attribute convergence in community composition or coverage gaps.

\FloatBarrier

\subsection*{Scale-adjusted city profiles remained multidimensional}

\begin{figure}[htbp]
\centering
\includegraphics[width=\linewidth,height=0.72\textheight,keepaspectratio]{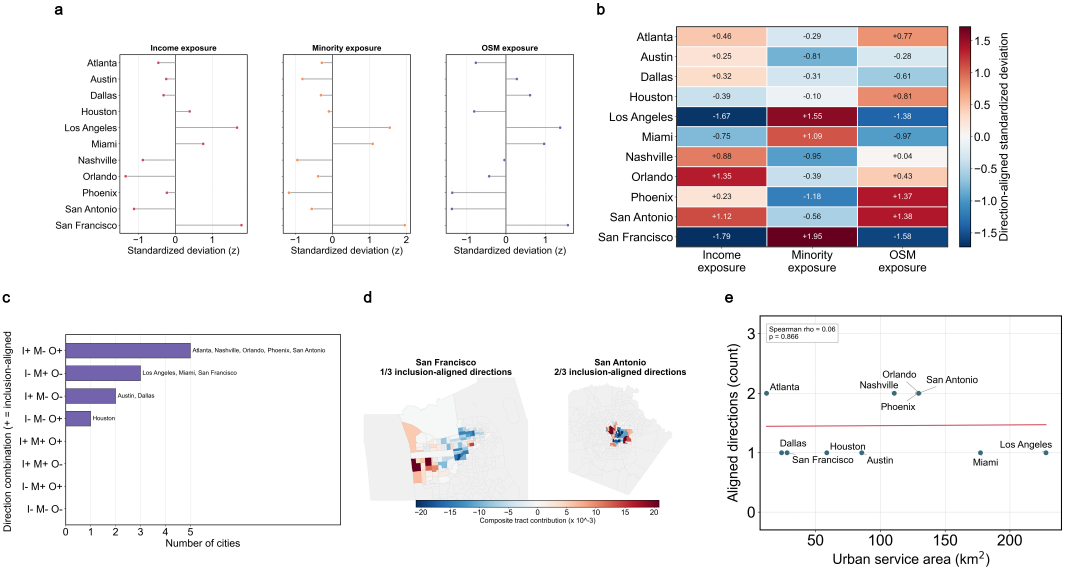}
\caption{\textbf{Cities retain different scale-adjusted eligibility profiles.} \textbf{a}, Standardized deviations from the cross-city service-area baseline. \textbf{b}, The same deviations aligned to the pre-specified priority direction. \textbf{c}, Counts of the eight possible three-attribute sign combinations. \textbf{d}, Tract contributions for contrasting San Francisco and San Antonio profiles. \textbf{e}, Service area and the number of aligned dimensions. Zero denotes a statistical baseline rather than an equity threshold.}
\label{fig:profiles}
\end{figure}

Figure~\ref{fig:profiles}a compares each city's attribute exposure with the value associated with its service area in the 11-city log--log model. We divided residuals by the model root mean squared error and aligned their signs so that positive values corresponded to lower income, higher minority share or lower \OSM accessibility. Zero is the fitted cross-city baseline, not an equity threshold.

The direction-aligned residuals retained distinct combinations (Fig.~\ref{fig:profiles}b). San Francisco had values of \(-1.79\) for income, \(+1.95\) for minority share and \(-1.58\) for \OSM accessibility. San Antonio showed the opposite three-sign profile, \(+1.12\), \(-0.56\) and \(+1.38\), respectively. Los Angeles (\(-1.67,+1.55,-1.38\)) and Miami (\(-0.75,+1.09,-0.97\)) shared San Francisco's signs, whereas Atlanta, Nashville, Orlando, Phoenix and San Antonio combined positive income and \OSM residuals with a negative minority-share residual. These contrasts indicate that a city positioned in the pre-specified priority direction for one attribute was not necessarily positioned similarly for another.

Only four of the eight possible sign combinations occurred (Fig.~\ref{fig:profiles}c). Five cities aligned with one priority direction and six aligned with two; none aligned with all three. Tract contribution maps for San Francisco and San Antonio also contained interspersed positive and negative contributions within each city (Fig.~\ref{fig:profiles}d), showing that the city-level residuals aggregate spatially mixed local values. The number of aligned dimensions was nearly unrelated to service area (Spearman \(\rho=0.06\), \(P=0.866\), \(n=11\); Fig.~\ref{fig:profiles}e). The observed area ordering therefore did not provide a one-dimensional ranking of spatial inclusion.

\FloatBarrier

\subsection*{Boundary changes lacked a common directional trajectory}

\begin{figure}[htbp]
\centering
\includegraphics[width=\linewidth,height=0.72\textheight,keepaspectratio]{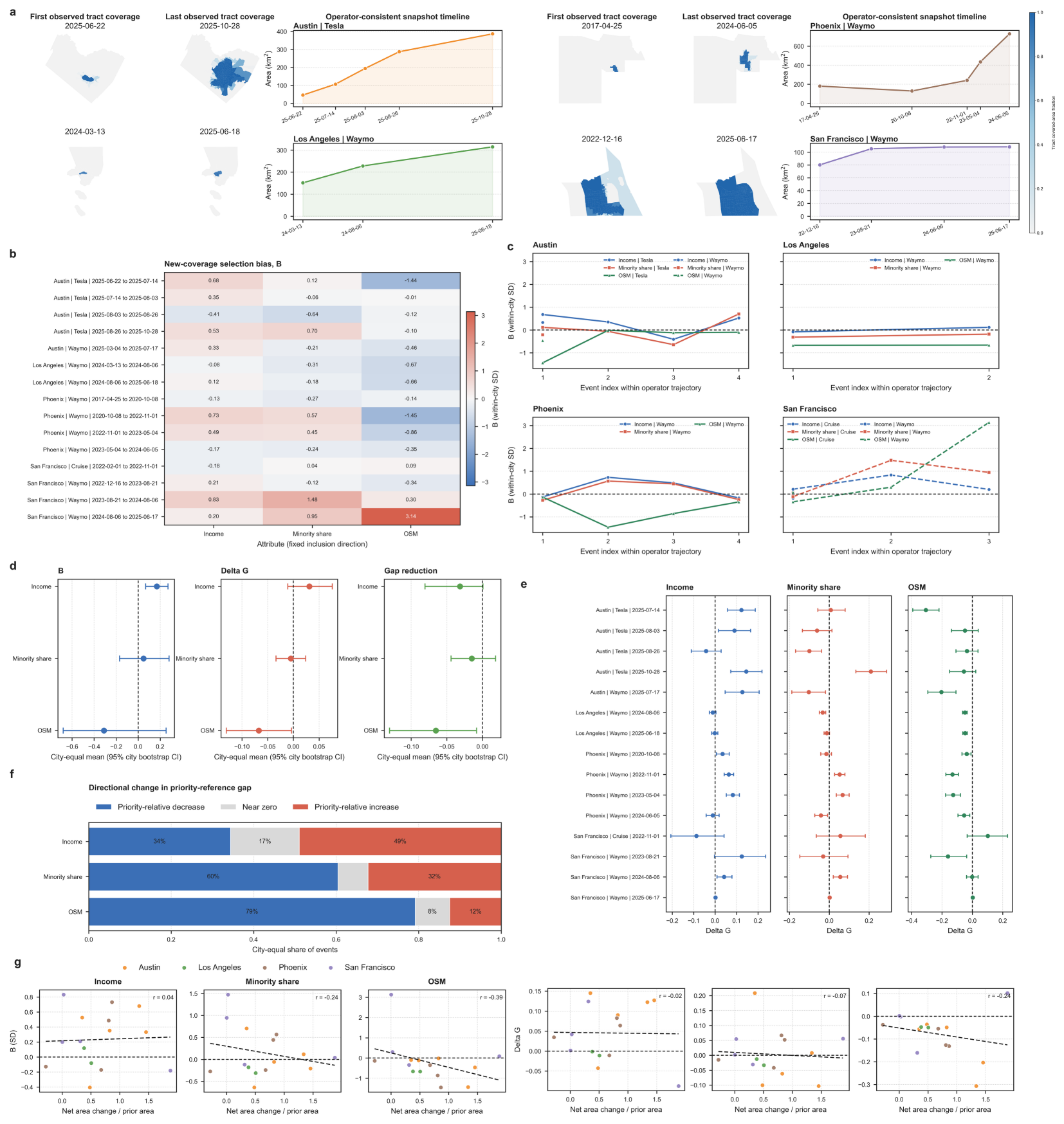}
\caption{\textbf{Observed boundary changes lack a common inclusion trajectory.} \textbf{a}, First and last tract coverage proxies and operator-consistent service-area timelines. \textbf{b}, New-coverage selection \(B\) for 15 events and three attributes. \textbf{c}, Event sequences within city--operator trajectories. \textbf{d}, City-equal means and city-bootstrap intervals for \(B\), \(\Delta G\) and \(I\). \textbf{e}, Event-level \(\Delta G\) with tract-bootstrap intervals. \textbf{f}, City-equal directional shares. \textbf{g}, Relative net area change against \(B\) and \(\Delta G\).}
\label{fig:changes}
\end{figure}

We next examined 15 operator-consistent adjacent changes rather than inferring temporal change from the cross-section. Fourteen events had positive net area change; the Phoenix 2017--2020 event had a net contraction of 51.1~km$^2$. We refer to all observations as boundary changes because additions and losses could occur in the same event. Figure~\ref{fig:changes}a shows different temporal patterns: Austin and Los Angeles expanded across the displayed pairs, San Francisco changed little after an earlier increase, and Phoenix contracted before later expansion.

Three event statistics separated newly covered populations from whole-city redistribution. \(B\) measures whether additions were oriented towards the pre-specified priority direction, \(\Delta G\) measures the directional change in the priority--reference coverage gap, and \(I\) measures reduction in the absolute gap:
\begin{equation}
B_{jke}=\frac{\sum_i p_{ij}m_{ije}q_{ijke}}{\sum_i p_{ij}m_{ije}},
\qquad
\Delta G_{jke}=G_{jke,t_1}-G_{jke,t_0},
\qquad
I_{jke}=|G_{jke,t_0}|-|G_{jke,t_1}|.
\label{eq:eventmetrics}
\end{equation}
A positive \(B\) concerns additions only. A positive \(\Delta G\) denotes movement towards the priority group but can occur while an already positive gap moves farther from zero; only \(I>0\) denotes absolute convergence.

Event values changed sign across attributes and trajectories (Fig.~\ref{fig:changes}b,c). For example, the first Austin Tesla event combined \(B=0.68\) for income with \(B=-1.44\) for \OSM accessibility, while the last San Francisco Waymo event combined \(B=0.20\), 0.95 and 3.14 for income, minority share and \OSM accessibility. These within-event contrasts illustrate why a single label for an expansion would conceal attribute-specific directions.

After averaging events within operator trajectories, operators within cities and the four cities equally, mean \(B\) was 0.169 for income (\CI from the city bootstrap, 0.068 to 0.271), 0.048 for minority share (\(-0.168\) to 0.281) and \(-0.310\) for \OSM accessibility (\(-0.681\) to 0.254; Fig.~\ref{fig:changes}d). Only the income interval excluded zero. The corresponding mean \(\Delta G\) values were 0.031 (\(-0.011\) to 0.076), \(-0.005\) (\(-0.034\) to 0.024) and \(-0.067\) (\(-0.130\) to \(-0.004\)). Mean \(I\) values were \(-0.031\) (\(-0.081\) to 0.001), \(-0.015\) (\(-0.044\) to 0.018) and \(-0.065\) (\(-0.130\) to \(-0.008\)). Income additions were oriented towards lower-income tracts on average, but the absolute income gap did not show corresponding convergence. For \OSM accessibility, both the directional and absolute-gap intervals were below zero, indicating movement away from the pre-specified lower-accessibility direction among these observed cities.

Event-level tract-bootstrap intervals for \(\Delta G\) excluded zero in eight income events, all positive; eight minority-share events, split evenly between positive and negative; and nine \OSM events, all negative (Fig.~\ref{fig:changes}e). These intervals treat tracts as exchangeable and do not model spatial dependence. With \(|\Delta G|\le0.01\) classified as near zero, the city-equal shares of increase, near-zero change and decrease were 49.0\%, 16.7\% and 34.4\% for income; 32.3\%, 7.3\% and 60.4\% for minority share; and 12.5\%, 8.3\% and 79.2\% for \OSM accessibility (Fig.~\ref{fig:changes}f). These are directional categories, not labels of improvement. Relative net area change had correlations of 0.041, \(-0.236\) and \(-0.395\) with \(B\), and \(-0.015\), \(-0.075\) and \(-0.237\) with \(\Delta G\), for income, minority share and \OSM accessibility, respectively (Fig.~\ref{fig:changes}g). The weak and attribute-dependent correlations provide no evidence of a common relationship between event size and inclusion direction.

\FloatBarrier

\subsection*{Coverage remained concentrated across urban tracts}

\begin{figure}[htbp]
\centering
\includegraphics[width=\linewidth,height=0.72\textheight,keepaspectratio]{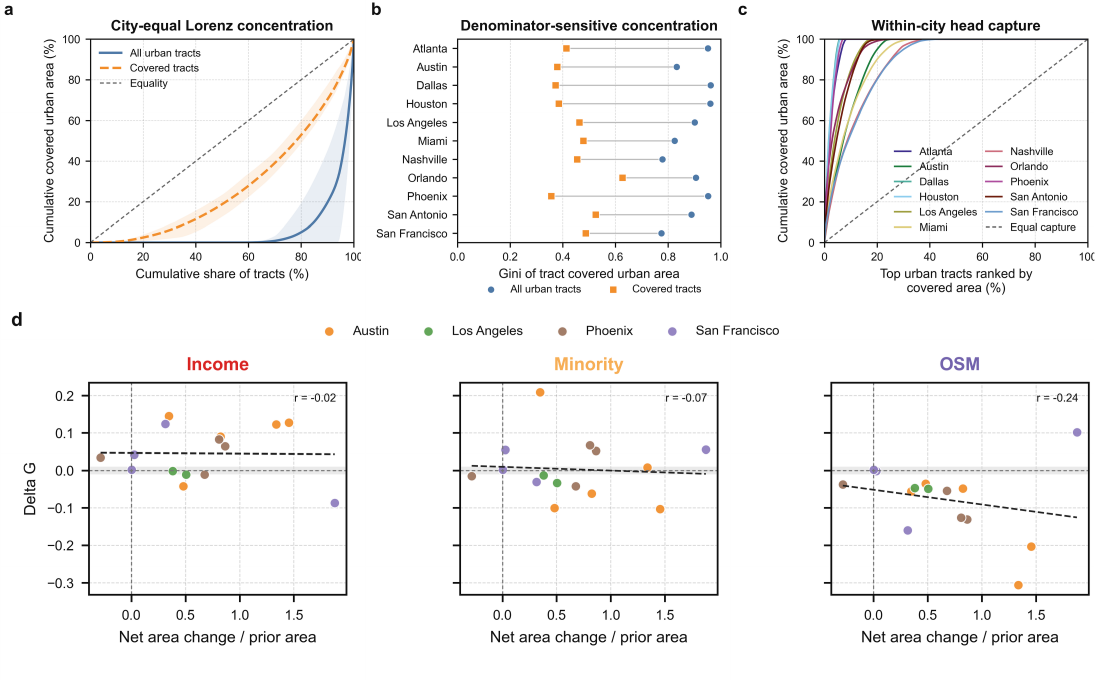}
\caption{\textbf{Coverage remains concentrated as boundary scale and directional gap change diverge.} \textbf{a}, City-equal Lorenz curves across all urban tracts and covered tracts. Shading is the inter-city 10th--90th percentile range, not a confidence interval. \textbf{b}, City Gini coefficients under both denominators. \textbf{c}, Within-city head-capture curves. \textbf{d}, Relative net area change and \(\Delta G\) for the 15 events.}
\label{fig:concentration}
\end{figure}

Coverage was concentrated under both tract denominators (Fig.~\ref{fig:concentration}a,b). When zero-coverage urban tracts were retained, city Gini coefficients ranged from 0.774 to 0.961, with a city mean of 0.884. When the denominator was restricted to tracts with positive coverage, the range was 0.356 to 0.626 and the mean was 0.449. The 0.435 difference between the two means indicates that much of the measured concentration was associated with the extensive margin between covered and uncovered tracts, although covered tracts also received unequal amounts of covered urban land.

The head-capture curves provide a complementary reading (Fig.~\ref{fig:concentration}c). The 10\% of tracts with the most covered urban land accounted for a city mean of 80.6\% of total covered urban land, ranging from 54.5\% to 100\%. San Francisco and Nashville had the lowest values, 54.5\% and 55.2\%, whereas Atlanta, Dallas, Houston and Phoenix approached 100\%. Thus, a small share of tracts accounted for most mapped area in many cities even when total service footprints differed greatly.

Positive net area changes still coincided with positive, near-zero and negative \(\Delta G\) values (Fig.~\ref{fig:concentration}d). Correlations between relative net area change and \(\Delta G\) were \(-0.015\) for income, \(-0.075\) for minority share and \(-0.237\) for \OSM accessibility. This panel reinforces the distinction between territorial change and distributional direction, without implying that concentration caused any event-level gap.

\FloatBarrier

\subsection*{Selected outcomes departed from matched spatial alternatives}

To distinguish observed social outcomes from the geometry of adding and losing a given amount of contiguous urban land, we generated 1,000 outcome-blind alternatives for each event. Every accepted alternative matched observed gross added and lost area to floating-point precision and preserved the numbers of added and lost connected components. One event used the strict matching tier, five used moderate constraints and nine used topology-only constraints. Event dates, gross added and lost areas and selected tiers are reported in Supplementary Table~1. All 15 events reached 1,000 alternatives, producing 15,000 formal proposals (Supplementary Figs.~1--3). Further event-level diagnostics and interpretation are provided in the Supplementary Results.

Event-level \(\Delta G\) proposal distributions are shown in Supplementary Fig.~4. Income \(\Delta G\) was close to the city-equal proposal centre: the observed value was 0.031 and the proposal mean was 0.032, with lower-tail percentile 0.478 and \(Z^{\mathrm{CF}}=-0.051\). Income \(I\) was lower than its proposal mean (\(-0.031\) versus \(-0.005\); percentile 0.033; \(Z^{\mathrm{CF}}=-1.952\)), while income \(B\) was above its proposal mean (percentile 0.794; \(Z^{\mathrm{CF}}=0.828\)). Minority-share departures were smaller: the percentile was 0.062 for \(\Delta G\), 0.271 for \(I\) and 0.169 for \(B\). Complete city-equal summaries and event-level ranks are reported in Supplementary Table~2 and Supplementary Fig.~5.

All three \OSM outcomes occupied the lower boundary of their formal city-equal distributions. Observed \(\Delta G=-0.067\) compared with a proposal mean of \(-0.017\) (percentile \(1/1001=0.001\), \(Z^{\mathrm{CF}}=-3.322\)); observed \(I=-0.065\) compared with \(-0.009\) (percentile 0.001, \(Z^{\mathrm{CF}}=-4.526\)); and observed \(B=-0.310\) compared with 0.016 (percentile 0.001, \(Z^{\mathrm{CF}}=-4.484\)). These lower-tail positions were calculated within the specified proposal generator and are not conventional two-sided \(P\) values or evidence of operator intent.

Four outcome-blind sensitivity settings completed all events (Supplementary Fig.~6). Across capacity-weighted, compact-frontier, exact-touch and relaxed settings, \OSM \(Z^{\mathrm{CF}}\) ranged from \(-6.87\) to \(-3.10\) for \(\Delta G\), \(-7.33\) to \(-4.34\) for \(I\), and \(-7.55\) to \(-4.21\) for \(B\); income \(I\) ranged from \(-3.57\) to \(-1.99\). The direction was stable across these complete variants, although its magnitude depended on the generator. A tighter setting completed 14 of 15 events and was not pooled. Because nine formal events required topology-only matching, the alternatives should be interpreted as spatial benchmarks rather than operationally equivalent service plans.

\section*{Discussion}

\subsection*{Territorial scale and spatial inclusion}

The observed geofences associated with commercially oriented Level 4 robotaxi deployment were larger where aggregate potential exposure was higher, but their distributional profiles did not follow a common inclusion trajectory. Three results support this distinction. First, the 20-fold range in urban coverage share and the different rankings of area, population and denominator-relative coverage show that service scale depends on the quantity being measured. Second, no city aligned with all three scale-adjusted priority directions, and the number of aligned dimensions was nearly unrelated to area. Third, the 15 boundary changes combined a positive city-equal income \(B\) with negative \OSM \(B\), \(\Delta G\) and \(I\). Territorial growth and spatial inclusion were therefore empirically separable in this archive.

This separation refines how urban scaling and mobility concepts apply to a bounded private service. Aggregate quantities can be associated with system size while their internal distribution remains contingent on local geography and measurement \cite{lu2024waste,succar2024firearm,carleton2025wealth,chen2025railways,li2025technology,tan2025population,xu2025africa,duransala2026climate}. The identity \(E=SD^PD^R\) shows that attribute-weighted exposure can differ with covered land, population density or community composition. Likewise, \(B\), \(\Delta G\) and \(I\) answer different questions about additions, directional redistribution and movement towards parity. Their disagreement is informative rather than contradictory. The heterogeneous profiles are consistent with boundaries being conditioned by city-specific circumstances, but they do not identify path dependence or any other mechanism. Road geometry, permits, depots, fleet range, demand, political agreements, mapping confidence and archival completeness remain plausible unobserved correlates \cite{xue2022roads,deng2023percolation,gazmeh2024charging,gravier2024activities,prietocuriel2025sprawl,renninger2025mixing,gan2025healthcare,xia2026hospital,parsafard2019trajectory,li2025taxi}.

The spatial benchmark narrows one interpretation without converting the analysis into a causal design. Exact matching on gross added and lost area indicates that the lower-tail \OSM results were not reproduced by the proposal distribution merely because events changed a particular amount of urban land. However, the benchmark represents tract adjacency and selected topology constraints, not legal, safety or operational feasibility. The result therefore identifies an unusual spatial association within a defined alternative set. It does not identify why the observed boundaries differed from those alternatives.

\subsection*{Policy relevance and limits}

The findings support three directly linked reporting practices. First, because the archive contained public, limited-access, announced or testing stages, operators and cities should publish machine-readable boundaries with effective dates, operator identities and service-status labels. Second, 14 of the 15 events had positive net growth, yet 11 combined additions with losses; updates should therefore report gross added, gross lost and retained territory rather than describe every revision as expansion. Third, because mean all-tract concentration was 0.884 and area was weakly associated with gap direction, service-area totals should be accompanied by urban coverage share, potentially covered population, community composition, coverage gaps and concentration. These disclosures would not impose a single fairness standard; they would make alternative definitions and denominators auditable.

Several limitations bound the policy interpretation. Mapped eligibility is a necessary but insufficient condition for realized access and does not measure vehicle availability, operating hours, fares, waiting time, disability access, trip completion, demand or service quality. The archive covers commercially oriented Level 4 deployment, but snapshots differ in supervision and access status and should not all be read as unsupervised public service. Population was allocated proportionally within tract urban land, income used population rather than household weights, and \OSM accessibility is an incomplete place-based proxy. The structural comparison uses 11 asynchronous snapshots; the dynamic comparison uses only four cities, six operator trajectories and 15 adjacent archived events. Classical cross-city intervals, four-city bootstrap intervals and tract bootstraps represent different sources of variation and do not account fully for spatial dependence or boundary measurement error. Finally, the spatial-benchmark conclusions depend on the proposal generator, and the prevalence of topology-only matching limits claims of operational equivalence. Additional limitations of the proposal benchmark are detailed in the Supplementary Note.

Within these boundaries, the analysis indicates that a larger private service territory is not sufficient evidence of broader spatial inclusion. Versioned geofences make this distinction observable because they connect a mutable digital rule to the urban land and populations placed inside it. Evaluating commercial Level 4 robotaxi deployment therefore requires attention not only to how much territory is mapped, but also to which communities enter or leave the boundary, whether existing gaps move towards parity, how concentrated eligibility remains and whether observed changes differ from transparent spatial alternatives.

\section*{Methods}

\subsection*{Study scope and boundary archive}

The study combined a cross-sectional structural design with a repeated-boundary event design. Its estimand was \emph{mapped service eligibility}: a location was eligible in the limited sense that it lay inside a documented geofence. The archive represents commercially oriented Level 4 robotaxi deployment, including public service, limited-access, announced or testing stages. We did not classify every snapshot as unsupervised public commercial service, and status differences were treated as scope information rather than an outcome.

Boundary geometries came from documented operator, regulatory or contemporaneous service materials. Each geometry was indexed by city, operator and snapshot date. After deduplication, the archive contained 29 snapshots from 25 April 2017 to 7 April 2026, covering 14 city--operator records and six operators. Eleven cities had reconstructable boundaries that intersected the common urban geography: Atlanta, Austin, Dallas, Houston, Los Angeles, Miami, Nashville, Orlando, Phoenix, San Antonio and San Francisco.

One snapshot per city was designated before the structural comparison. Repeated observations in Austin, Los Angeles, Phoenix and San Francisco formed the dynamic sample. Within city and operator, consecutive archived snapshots defined events: four Tesla and one Waymo event in Austin, two Waymo events in Los Angeles, four Waymo events in Phoenix, one Cruise and three Waymo events in San Francisco. A single San Francisco Zoox snapshot contributed to the archive but not to an event. The resulting 15 events represent adjacency in the collected archive; unobserved intermediate updates may have occurred.

\subsection*{Urban geography and tract attributes}

The spatial denominator was 2020 Census urban-area land rather than municipal area or complete tract geometry \cite{census2020urban}. Population, median household income and race and ethnicity counts came from project tract tables derived from American Community Survey five-year data \cite{censusacs}. GEOIDs were normalized to 11 characters; duplicate or malformed identifiers were rejected. Area calculations used projected metre coordinates. Covered area was bounded by tract urban area and coverage fractions by \([0,1]\).

Tracts without urban land were excluded. Spatial area summaries retained valid zero-population tracts, whereas population and attribute analyses required positive population and complete values for all three attributes. Income strings were numericized, with \enquote{250,000+} represented by its lower bound of 250,000 and dashes or blanks treated as missing. Zero income values were retained. Minority share was normalized to \([0,1]\) when necessary. The \OSM accessibility measure was transformed as \(\ln(1+x)\); it is a reproducible place-based proxy rather than a complete measure of transport disadvantage \cite{boeing2017osmnx}.

\subsection*{Mapped eligibility and structural measures}

For tract \(i\), city \(j\) and snapshot \(t\), let \(U_{ij}\) denote urban land, \(A_{ijt}=\operatorname{Area}(U_{ij}\cap B_{jt})\) covered urban land and \(p_{ij}\) population. Coverage \(c_{ijt}\) follows Eq.~\ref{eq:coverage}. City service area, urban coverage share and potentially covered population were
\begin{equation}
S_{jt}=\sum_i A_{ijt},\qquad
C^{\mathrm{urban}}_{jt}=\frac{\sum_i A_{ijt}}{\sum_i U_{ij}},\qquad
P^{\mathrm{cov}}_{jt}=\sum_i p_{ij}c_{ijt}.
\label{eq:scale}
\end{equation}
The population estimate assumes uniform population within each tract's urban land.

For attribute \(k\), aggregate exposure was \(E_{jkt}=\sum_i x_{ijk}p_{ij}c_{ijt}\). Covered-population density and composition were \(D^P_{jt}=P^{\mathrm{cov}}_{jt}/S_{jt}\) and \(D^R_{jkt}=E_{jkt}/P^{\mathrm{cov}}_{jt}\), yielding Eq.~\ref{eq:identity}. We fitted ordinary least squares models for \(\ln E\), \(\ln D^P\) and \(\ln D^R\) against \(\ln S\) across the 11 designated snapshots. The fitted exponents obeyed \(\beta^E_k=1+\beta^P+\beta^R_k\) because the logged outcomes sum observation by observation. Classical two-sided 95\% intervals used the \(t\) distribution with \(n-2\) degrees of freedom. These models describe an asynchronous cross-section, not within-city change.

Priority directions were defined before comparison as lower income, higher minority share and lower \OSM accessibility. For each attribute we calculated the population-weighted mid-distribution \(F^w\); priority rank \(r_{ijk}\) equalled \(F^w\) for high-priority values and \(1-F^w\) for low-priority values. Priority-oriented composition and the static priority--reference gap were
\begin{equation}
Q_{jk}=\frac{\sum_i p_{ij}c_{ij}r_{ijk}}{\sum_i p_{ij}c_{ij}},\qquad
G^{\mathrm{static}}_{jk}=
\frac{\sum_{i\in\mathcal P}p_{ij}c_{ij}}{\sum_{i\in\mathcal P}p_{ij}}
-
\frac{\sum_{i\in\mathcal R}p_{ij}c_{ij}}{\sum_{i\in\mathcal R}p_{ij}}.
\label{eq:static}
\end{equation}
Groups were split at the population-weighted city median, with income and \OSM priority groups at or below the median and minority-share priority groups above it. We regressed \(Q\) and \(G^{\mathrm{static}}\) directly on \(\ln S\).

\subsection*{Scale-adjusted city profiles}

For each attribute, we standardized the residual from the same \(\ln E\)--\(\ln S\) model by its root mean squared error,
\begin{equation}
\widetilde z_{jk}=s_k\frac{\ln E_{jk}-(\widehat\alpha_k+\widehat\beta_k\ln S_j)}
{\sqrt{n^{-1}\sum_j[\ln E_{jk}-(\widehat\alpha_k+\widehat\beta_k\ln S_j)]^2}},
\label{eq:residual}
\end{equation}
where \(s_k=-1\) for income and \OSM accessibility and \(s_k=+1\) for minority share. We counted attributes with \(\widetilde z>0\) and calculated Spearman correlation with service area. Residuals are in-sample deviations, not causal effects or leave-one-out predictions.

\subsection*{Boundary-change measures and uncertainty}

Old and new tract tables were outer-joined by GEOID; absent coverage was set to zero. Population and attributes were taken from the newer snapshot when available and otherwise from the older one. Added and lost coverage fractions were \(m_{ije}=\max(c_{ij,t_1}-c_{ij,t_0},0)\) and \(\ell_{ije}=\max(c_{ij,t_0}-c_{ij,t_1},0)\). Gross added and lost areas summed the corresponding positive tract-area differences.

Within each event, attributes were standardized by population-weighted mean and standard deviation:
\begin{equation}
q_{ijke}=s_k\frac{x_{ijke}-\bar{x}^{\,w}_{jke}}{\sigma^{w}_{jke}}.
\label{eq:qdynamic}
\end{equation}
Values with zero or invalid standard deviation were missing. Dynamic priority and reference groups were defined by \(q\ge0\) and \(q<0\), respectively. Their population-weighted coverage difference at time \(t\) was
\begin{equation}
G^{\mathrm{dyn}}_{jket}=
\frac{\sum_i p_{ij}c_{ijt}\mathbf{1}(q_{ijke}\ge0)}{\sum_i p_{ij}\mathbf{1}(q_{ijke}\ge0)}
-
\frac{\sum_i p_{ij}c_{ijt}\mathbf{1}(q_{ijke}<0)}{\sum_i p_{ij}\mathbf{1}(q_{ijke}<0)}.
\label{eq:dynamicgap}
\end{equation}
\(B\), \(\Delta G\) and \(I\) then followed Eq.~\ref{eq:eventmetrics}. Dynamic mean-based groups differ from the median-based static groups, so their gap magnitudes are not interchangeable.

Event-level intervals for \(\Delta G\) used 10,000 tract resamples with replacement for each event and attribute. The procedure treats tracts as exchangeable and does not model spatial autocorrelation. We classified \(\Delta G>0.01\), \(|\Delta G|\le0.01\) and \(\Delta G<-0.01\) as priority-relative increase, near zero and decrease. For city-equal summaries, events were first averaged within city--operator trajectory, then operators within city, and finally the four cities equally. We resampled four city means with replacement 10,000 times and reported percentile intervals.

\subsection*{Coverage concentration}

For sorted non-negative tract covered areas \(a_{(1)}\le\cdots\le a_{(n)}\), concentration was
\begin{equation}
\mathcal G_j=\frac{2\sum_{r=1}^{n_j}r a_{(r)j}}{n_j\sum_{r=1}^{n_j}a_{(r)j}}-\frac{n_j+1}{n_j}.
\label{eq:gini}
\end{equation}
We calculated Gini coefficients for all urban tracts, retaining zeros, and for covered tracts only. Lorenz curves were ordered from low to high covered area. Head-capture curves were ordered from high to low and reported the covered-area share in the top 1\%, 5\%, 10\% and 20\% of tracts. Curves were averaged equally across cities.

\subsection*{Topology-aware spatial benchmark}

Each event was decomposed into observed added, lost and retained urban land:
\begin{equation}
\mathcal A^{\mathrm{obs}}=(B_{t_1}\setminus B_{t_0})\cap U,\quad
\mathcal L^{\mathrm{obs}}=(B_{t_0}\setminus B_{t_1})\cap U,\quad
\mathcal R^{\mathrm{obs}}=(B_{t_0}\cap B_{t_1})\cap U.
\label{eq:sets}
\end{equation}
Tract addition capacity was \(C_i^+=\max(U_i-A_{i0},0)\), and loss capacity was \(C_i^-=\max(A_{i0},0)\). Tracts with urban land formed graph nodes; projected polygons that touched or were within 1~m were adjacent. The tolerance addresses geometric precision and does not represent road connectivity. Change areas no larger than \(\max\{1,\min(1000,0.001T)\}\)~m$^2$ were excluded from active-node counts.

The generator sampled losses before additions. Seeds were selected according to whether observed components were attached to retained coverage, and components grew along eligible tract frontiers. A node could not merge two growing components, and a tract lost in a proposal could not be re-added. Partial allocation of the final tract enabled exact area matching. Every accepted proposal \(m\) satisfied
\begin{equation}
\sum_i a_i^{(m)}=A^+,\quad
\sum_i \ell_i^{(m)}=A^-,\quad
K_+^{(m)}=K_+^{\mathrm{obs}},\quad
K_-^{(m)}=K_-^{\mathrm{obs}}.
\label{eq:constraints}
\end{equation}

An outcome-blind pilot made at most 100 attempts per tier and selected the first tier with at least five accepted proposals. Strict matching allowed a difference of \(\max(2,25\%)\) in changed-tract count and \(\max(0.25\text{ step},35\%)\) in mean graph distance, with exact final and attached component counts. Moderate matching used \(\max(2,50\%)\), \(\max(0.5\text{ step},75\%)\) and component tolerance \(\pm1\). Topology-only matching used \(\max(2,100\%)\), no distance constraint and component tolerance \(\pm2\). All tiers retained the exact area and changed-component constraints in Eq.~\ref{eq:constraints}. Income, minority share, \OSM accessibility and outcome statistics were excluded from proposal generation.

Formal generation targeted 1,000 proposals per event using base seed 20260829 and deterministic event-specific seeds. All events met the target. Proposal outcomes used the same \(q\), group and metric definitions as observed events. Lower-tail position, standardized departure and Monte Carlo standard error were
\begin{equation}
\widehat p(T)=\frac{1+\sum_{m=1}^{M}\mathbf{1}[T^{(m)}\le T^{\mathrm{obs}}]}{M+1},\quad
Z^{\mathrm{CF}}(T)=\frac{T^{\mathrm{obs}}-\overline T^{\mathrm{CF}}}{s(T^{\mathrm{CF}})},\quad
\operatorname{MCSE}(\widehat p)=\sqrt{\frac{\widehat p(1-\widehat p)}{M+1}}.
\label{eq:cfstats}
\end{equation}
Proposal identifier \(m\) indexed one draw per event. We applied the same event-to-operator-to-city-to-equal-city hierarchy to each of the 1,000 joint draws and to the observed statistic. The empirical positions are descriptive ranks within the generated distribution.

Five outcome-blind sensitivity variants assessed dependence on proposal construction. Capacity-weighted sampling weighted frontier nodes by remaining capacity. Compact-frontier sampling favoured nodes adjacent to more selected nodes in the same component. Exact-touch set the adjacency tolerance to zero. Tighter and relaxed variants narrowed or widened tract-count, distance and component tolerances. Each variant requested 250 proposals per event and required at least 200. Capacity-weighted, compact-frontier, exact-touch and relaxed variants completed 15 events; tighter completed 14 and was not pooled. Additional details of the tract graph, matching tiers, representative-proposal selection and city-equal aggregation are provided in the Supplementary Methods.

\subsection*{Statistical analysis and scope of inference}

Conventional \(P\) values were two-sided. No multiple-comparison adjustment was applied because the quantities were treated as connected descriptive estimands rather than independent discovery tests. Calculations used Python, NumPy, pandas, SciPy, Shapely and Matplotlib. Boundary, tract and proposal tables were indexed by city, operator, date and GEOID. Proposal records included random seeds, input hashes, software environment, matching status and accepted proposal counts.

The analysis used aggregate geographic and tract data and contained no individual trip records or personally identifiable information. It does not estimate realized access, operator intent, discrimination or a causal effect of tract attributes on boundary placement. Candidate boundaries are mathematical spatial alternatives and are not asserted to be legal, safe or operationally feasible.

\section*{Data availability}

Processed tract-level boundary intersections, figure source tables, the snapshot manifest and proposal diagnostics are retained in the project archive. A public release should include machine-readable provenance for each boundary geometry and comply with operator, Census and \OSM terms. Census urban-area and American Community Survey data are available from the US Census Bureau \cite{census2020urban,censusacs}; \OSM data are available under the Open Database License.

\section*{Code availability}

Analysis code for structural scaling, scale-adjusted profiles, boundary-change metrics, concentration and topology-aware spatial-proposal generation is retained in the project archive. A release version should freeze the input manifest, software environment, seeds and hashes associated with the reported results.

\printbibliography[title={References}]

\end{document}


\maketitle
\thispagestyle{empty}

\begin{center}
\begin{minipage}{0.88\textwidth}
This Supplementary Information contains Supplementary Methods, two Supplementary Tables, Supplementary Results, one Supplementary Note and Supplementary Figs.~1--6. It expands the topology-aware spatial benchmark reported in the main Article. Throughout this document, \emph{counterfactual} refers to a generated spatial alternative under a stated proposal rule. It does not denote a causal intervention, an operationally feasible service plan or evidence of operator intent.
\end{minipage}
\end{center}

\vfill
{\setlength{\parskip}{0.18em}\tableofcontents}
\clearpage

\section{Supplementary Methods}

\subsection{Analysis scope and event construction}

The supplementary analysis concerns mapped service eligibility within documented geofences. It does not measure realized vehicle supply, operating hours, fares, waiting time, trip completion or road-level availability. The dynamic archive contained 15 operator-consistent adjacent boundary-change events from four cities and six city--operator trajectories. Events were formed by sorting archived snapshots within each city and operator and pairing adjacent observations. The snapshot dates, selected matching tiers and gross changed areas are reported in Supplementary Table~\ref{tab:events}.

For tract $i$, let $U_i$ denote Census urban land and let $A_{i0}$ and $A_{i1}$ denote covered urban land in the earlier and later snapshots. Added, lost and retained areas were
\begin{equation}
a_i=\max(A_{i1}-A_{i0},0),\qquad
\ell_i=\max(A_{i0}-A_{i1},0),\qquad
r_i=\min(A_{i0},A_{i1}).
\label{eq:eventparts}
\end{equation}
Gross added and lost areas were $A^+=\sum_i a_i$ and $A^-=\sum_i\ell_i$, and net area change was $A^+-A^-$. The term \emph{boundary change} was used for every event because additions and losses could occur together even when net change was positive.

\subsection{Attribute direction and event statistics}

Income, minority share and \OSM-based accessibility were aligned to pre-specified priority directions. Within each event and attribute $k$, tract values were standardized using the population-weighted mean and standard deviation:
\begin{equation}
q_{ik}=s_k\frac{x_{ik}-\bar{x}^{\,w}_k}{\sigma^w_k},
\qquad s_k=-1\ \text{for income and \OSM,}\quad s_k=+1\ \text{for minority share}.
\label{eq:q}
\end{equation}
Thus, $q_{ik}\geq0$ denoted lower income, higher minority share or lower \OSM-based accessibility, depending on the attribute. These directions define relative groups within an event and are not universal normative classifications.

With tract population $p_i$ and coverage fraction $c_{it}=A_{it}/U_i$, the priority--reference coverage gap was
\begin{equation}
G_{kt}=
\frac{\sum_i p_i c_{it}\mathbf{1}(q_{ik}\geq0)}{\sum_i p_i\mathbf{1}(q_{ik}\geq0)}-
\frac{\sum_i p_i c_{it}\mathbf{1}(q_{ik}<0)}{\sum_i p_i\mathbf{1}(q_{ik}<0)}.
\label{eq:gap}
\end{equation}
The three event outcomes were
\begin{equation}
\dG_k=G_{k1}-G_{k0},\qquad
I_k=|G_{k0}|-|G_{k1}|,\qquad
B_k=\frac{\sum_i p_i(a_i/U_i)q_{ik}}{\sum_i p_i(a_i/U_i)}.
\label{eq:outcomes}
\end{equation}
A positive $\dG$ denotes directional movement towards the pre-specified priority group, whereas $I>0$ denotes movement of the absolute gap towards zero. A positive $B$ denotes that added coverage was oriented towards the priority direction. The three quantities answer different questions and were not treated as interchangeable measures of improvement.

\subsection{Eligible tract graph and active change nodes}

Tracts containing urban land formed graph nodes. Two projected tract geometries were adjacent when they touched or lay within a fixed 1~m numerical tolerance. This tolerance accommodates geometric precision and does not represent road connectivity. For gross change $T$, a tract counted as an active changed node only when its changed area exceeded
\begin{equation}
\tau(T)=\max\{1,\min(1000,0.001T)\}\ \mathrm{m}^2.
\label{eq:threshold}
\end{equation}
Connected components were calculated on this graph. An added component was classified as attached when it overlapped or adjoined earlier coverage; a lost component was evaluated relative to the proposed final coverage. Area-weighted mean graph distance was measured in shortest-path steps, not metres or travel time. Area-weighted centroids were retained for diagnostics but were not formal acceptance constraints.

\begin{figure}[!htbp]
\centering
\includegraphics[width=\linewidth,height=0.68\textheight,keepaspectratio,trim=0 0 0 18,clip]{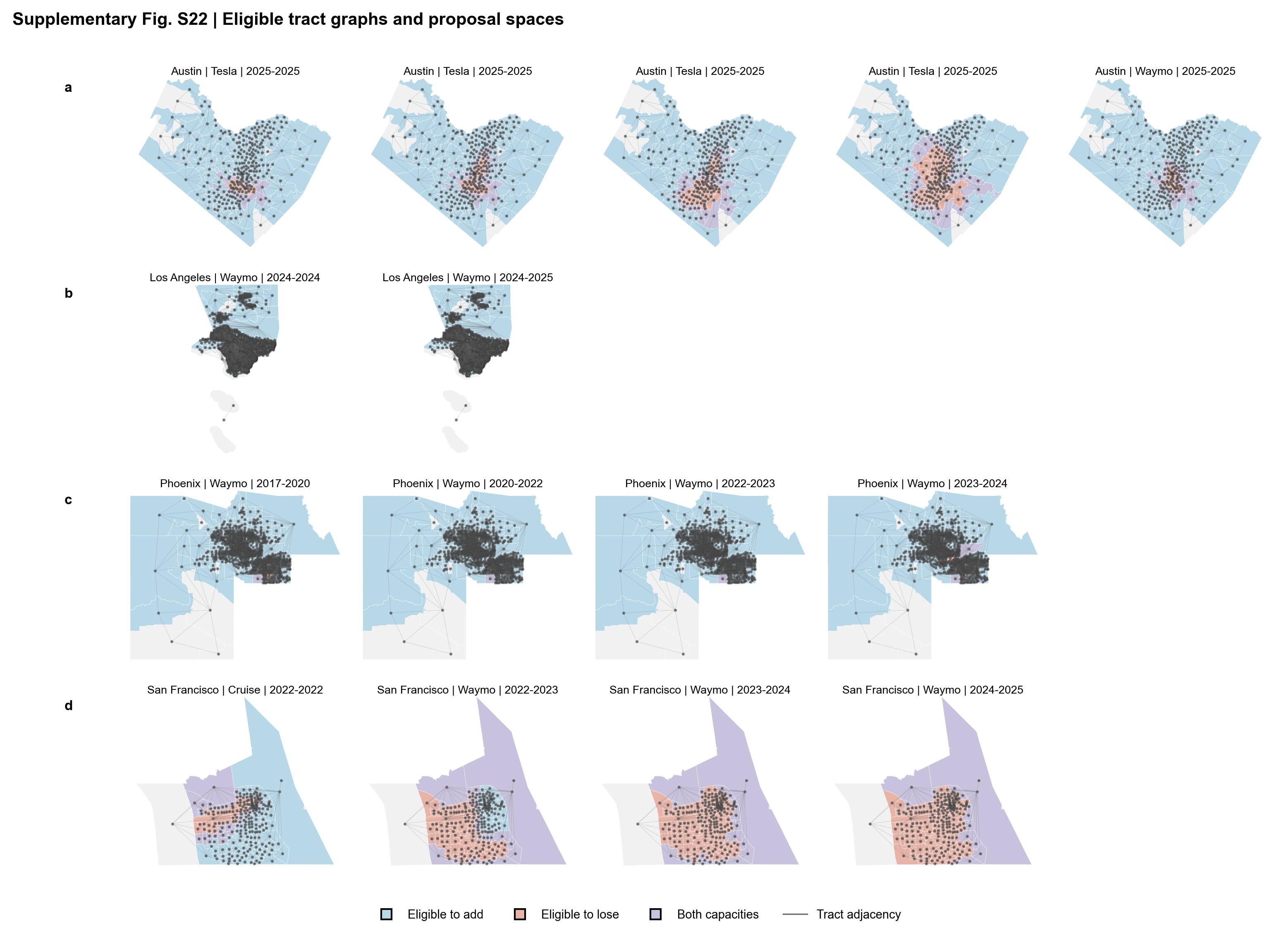}
\caption{\textbf{Eligible tract graphs and proposal spaces.} Each city occupies one row, and events run chronologically from left to right. Nodes are Census tracts containing urban land; edges connect projected tract geometries that touch or lie within the fixed 1~m numerical tolerance. Blue indicates capacity to add coverage, red indicates capacity to lose coverage and violet indicates both capacities. Social attributes do not define nodes, edges or eligibility. The San Francisco panels display the largest connected urban graph; all nodes were retained in source data and analysis.}
\label{fig:s1}
\end{figure}

The capacity to add coverage was $C_i^+=\max(U_i-A_{i0},0)$, and the capacity to lose coverage was $C_i^-=\max(A_{i0},0)$. Supplementary Fig.~\ref{fig:s1} visualizes these capacities and the adjacency graph. No income, minority-share or \OSM variable entered the graph, capacity definition, seed selection or proposal acceptance.

\subsection{Outcome-blind proposal generation}

For each event, losses were sampled before additions. The procedure selected non-adjacent seeds according to the observed numbers and attachment states of change components, then grew each component along eligible tract frontiers. A newly selected node could not merge two growing components, and a tract assigned a loss could not subsequently receive an addition in the same proposal. The final selected tract could be partially allocated, allowing the proposal to match continuous target area without rounding to whole tracts.

Every accepted proposal $m$ satisfied
\begin{equation}
\sum_i a_i^{(m)}=A^+,\qquad
\sum_i\ell_i^{(m)}=A^-,\qquad
K_+^{(m)}=K_+^{\mathrm{obs}},\qquad
K_-^{(m)}=K_-^{\mathrm{obs}},
\label{eq:exact}
\end{equation}
where $K_+$ and $K_-$ are the numbers of active added and lost components. The formal generator sampled eligible frontier nodes uniformly. Its alternatives preserve selected area and topology properties but are not asserted to satisfy legal, safety, road-network, fleet or commercial constraints.

\subsection{Matching tiers and outcome-free selection}

Three pre-specified matching tiers controlled additional differences from the observed event. The strict tier allowed a changed-tract-count difference of \(\max(2,25\%)\), an area-weighted mean graph-distance difference of \(\max(0.25\text{ step},35\%)\), and exact final and attached component counts. The moderate tier used \(\max(2,50\%)\), \(\max(0.5\text{ step},75\%)\) and component-count tolerances of \(\pm1\). The topology-only tier used \(\max(2,100\%)\), omitted the mean-distance constraint and used component-count tolerances of \(\pm2\). All tiers retained Eq.~\ref{eq:exact}.

Each tier received an outcome-blind pilot of at most 100 attempts. The first tier yielding at least five accepted geometries was selected for that event, in the fixed order strict, moderate and topology-only. All formal proposals for an event then used the selected tier. The pilot and tier selection did not inspect tract attributes or any value of $\dG$, $I$ or $B$.

\subsection{Representative proposal for map comparison}

\begin{figure}[p]
\centering
\includegraphics[width=\linewidth,height=0.70\textheight,keepaspectratio,trim=0 0 0 18,clip]{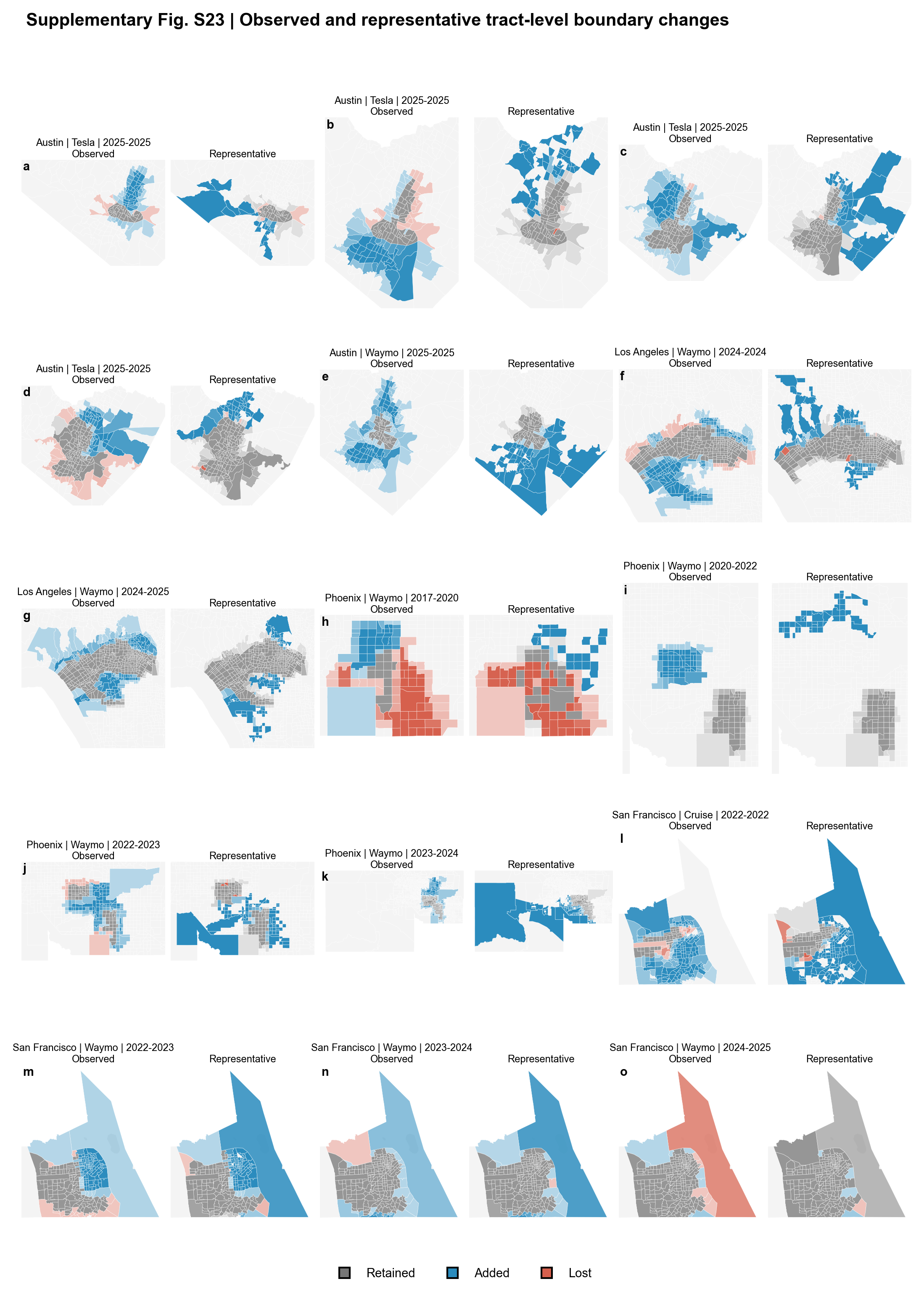}
\caption{\textbf{Observed and representative tract-level boundary changes.} For each event, the observed change is paired with the deterministic accepted proposal closest to the multivariate median of the nine proposal-outcome dimensions under the formal seed and selected tier. Grey denotes retained covered area, blue added area and red lost area; opacity reflects the fraction of urban tract area assigned to that state. Maps show tract-level allocation rather than unobserved within-tract road geometry. Representative proposals were selected only after outcome-blind generation and acceptance and did not affect any reported distribution.}
\label{fig:s2}
\end{figure}

Supplementary Fig.~\ref{fig:s2} pairs each observed change with one accepted proposal for visualization. After proposal generation and acceptance were complete, each proposal was scored by its standardized distance from the multivariate median of the nine outcome dimensions:
\begin{equation}
S_m=\frac{1}{|\mathcal K_m|}\sum_{k\in\mathcal K_m}
\left(\frac{y_{mk}-\widetilde y_k}{s_k}\right)^2.
\label{eq:representative}
\end{equation}
Here, \(\mathcal K_m\) contains valid dimensions, \(\widetilde y_k\) is the candidate median and \(s_k\) is the candidate standard deviation, replaced by 1 when invalid or zero. The lowest-scoring proposal was displayed. This post-generation choice did not affect proposal distributions, percentiles or standardized departures. The displayed proposal is not a fairness optimum and was not selected for geographic similarity to the observed map.

\subsection{Empirical position and city-equal aggregation}

The formal analysis retained 1,000 proposals for every event. For an observed statistic $T^{\mathrm{obs}}$ and proposal values $T^{(1)},\ldots,T^{(M)}$, the add-one-corrected lower-tail empirical percentile, standardized departure and Monte Carlo standard error were
\begin{equation}
\widehat p(T)=\frac{1+\sum_{m=1}^{M}\mathbf{1}[T^{(m)}\leq T^{\mathrm{obs}}]}{M+1},\qquad
\ZCF(T)=\frac{T^{\mathrm{obs}}-\overline T^{\mathrm{CF}}}{s(T^{\mathrm{CF}})},\qquad
\operatorname{MCSE}(\widehat p)=\sqrt{\frac{\widehat p(1-\widehat p)}{M+1}}.
\label{eq:cfstats}
\end{equation}
With $M=1{,}000$, the smallest reportable percentile was $1/1001\simeq0.001$. Percentiles are one-sided descriptive ranks within the generated distribution, not conventional two-sided $P$ values.

Aggregation proceeded from event to city--operator trajectory, from trajectory to city and then to an equal mean across Austin, Los Angeles, Phoenix and San Francisco. For every proposal identifier, one draw from every event was passed through the same hierarchy to form a joint city-equal alternative. This procedure prevented cities with more archived events from receiving greater weight.

\subsection{Sensitivity variants and reproducibility}

Five outcome-blind variants altered one aspect of the proposal construction. Capacity-weighted sampling weighted frontier nodes by remaining capacity. Compact-frontier sampling favoured nodes adjacent to more already selected nodes in the same component. Exact-touch adjacency changed the graph tolerance from 1~m to 0~m. Tighter constraints used changed-tract tolerances of 15\%, 35\% and 75\% across three tiers, distance tolerances of 20\% and 50\% where applicable, and distance floors of 0.1 and 0.25 graph step. Relaxed constraints used a changed-tract tolerance of 150\%, no distance constraint and final or attached component tolerances of \(\pm3\).

Each sensitivity variant requested 250 proposals per event and required at least 200. Four variants completed all 15 events. The tighter variant retained only 17 proposals for the Austin Tesla event from 14 July to 3 August 2025 and was therefore not aggregated. The formal run used base seed 20260829 and deterministic event-specific seeds. It retained 15,000 event-level proposals in total. Input hashes, software versions, selected tiers, attempt counts and random seeds were stored in the run records.

\clearpage
\section{Supplementary Tables}

\begin{longtable}{@{}p{3.55cm}p{2.0cm}p{2.0cm}p{2.05cm}S[table-format=3.3]S[table-format=3.3]@{}}
\caption{\textbf{Boundary-change events and formal matching tiers.} Added and lost areas refer to Census urban land intersected by the documented geofences. Values are rounded to three decimal places.}\label{tab:events}\\
\toprule
Event & Earlier date & Later date & Selected tier & {Added (km\(^2\))} & {Lost (km\(^2\))}\\
\midrule
\endfirsthead
\multicolumn{6}{l}{\small\itshape Supplementary Table~\thetable\ continued}\\
\toprule
Event & Earlier date & Later date & Selected tier & {Added (km\(^2\))} & {Lost (km\(^2\))}\\
\midrule
\endhead
\midrule
\multicolumn{6}{r}{\small\itshape Continued on next page}\\
\endfoot
\bottomrule
\endlastfoot
Austin, Tesla 1 & \mbox{2025-06-22} & \mbox{2025-07-14} & topology-only & 60.870 & 0.050\\
Austin, Tesla 2 & \mbox{2025-07-14} & \mbox{2025-08-03} & topology-only & 88.146 & 0.619\\
Austin, Tesla 3 & \mbox{2025-08-03} & \mbox{2025-08-26} & moderate & 93.154 & 0.075\\
Austin, Tesla 4 & \mbox{2025-08-26} & \mbox{2025-10-28} & topology-only & 102.218 & 2.589\\
Austin, Waymo 1 & \mbox{2025-03-04} & \mbox{2025-07-17} & moderate & 124.563 & 0.000\\
Los Angeles, Waymo 1 & \mbox{2024-03-13} & \mbox{2024-08-06} & topology-only & 78.995 & 2.564\\
Los Angeles, Waymo 2 & \mbox{2024-08-06} & \mbox{2025-06-18} & topology-only & 86.714 & 0.000\\
Phoenix, Waymo 1 & \mbox{2017-04-25} & \mbox{2020-10-08} & moderate & 54.423 & 105.560\\
Phoenix, Waymo 2 & \mbox{2020-10-08} & \mbox{2022-11-01} & moderate & 111.450 & 0.000\\
Phoenix, Waymo 3 & \mbox{2022-11-01} & \mbox{2023-05-04} & topology-only & 199.864 & 5.475\\
Phoenix, Waymo 4 & \mbox{2023-05-04} & \mbox{2024-06-05} & moderate & 294.387 & 0.000\\
San Francisco, Cruise 1 & \mbox{2022-02-01} & \mbox{2022-11-01} & topology-only & 54.485 & 1.559\\
San Francisco, Waymo 1 & \mbox{2022-12-16} & \mbox{2023-08-21} & topology-only & 25.406 & 0.234\\
San Francisco, Waymo 2 & \mbox{2023-08-21} & \mbox{2024-08-06} & strict & 2.707 & 0.008\\
San Francisco, Waymo 3 & \mbox{2024-08-06} & \mbox{2025-06-17} & topology-only & 0.340 & 0.069\\
\end{longtable}

\begin{table}[htbp]
\centering
\small
\caption{\textbf{City-equal observed statistics and formal proposal distributions.} Proposal summaries used 1,000 joint draws after event-to-trajectory-to-city aggregation. Percentiles are add-one-corrected lower-tail empirical positions. Values are rounded to three decimal places.}
\label{tab:global}
\begin{tabular}{@{}llS[table-format=-1.3]S[table-format=-1.3]S[table-format=1.3]S[table-format=1.3]S[table-format=-1.3]@{}}
\toprule
Attribute & Outcome & {Observed} & {Proposal mean} & {Proposal s.d.} & {Percentile} & {\(\ZCF\)}\\
\midrule
Income & \(\dG\) & 0.031 & 0.032 & 0.015 & 0.478 & -0.051\\
Income & \(I\) & -0.031 & -0.005 & 0.013 & 0.033 & -1.952\\
Income & \(B\) & 0.169 & 0.082 & 0.105 & 0.794 & 0.828\\
Minority share & \(\dG\) & -0.005 & 0.033 & 0.024 & 0.062 & -1.552\\
Minority share & \(I\) & -0.015 & -0.004 & 0.018 & 0.271 & -0.591\\
Minority share & \(B\) & 0.048 & 0.180 & 0.142 & 0.169 & -0.926\\
\OSM accessibility & \(\dG\) & -0.067 & -0.017 & 0.015 & 0.001 & -3.322\\
\OSM accessibility & \(I\) & -0.065 & -0.009 & 0.012 & 0.001 & -4.526\\
\OSM accessibility & \(B\) & -0.310 & 0.016 & 0.073 & 0.001 & -4.484\\
\bottomrule
\end{tabular}
\end{table}

\clearpage
\section{Supplementary Results}

\subsection{Proposal spaces differed across cities and events}

The eligible graphs show that the formal proposal space was conditioned on the earlier boundary and the surrounding urban tracts rather than on a common city-wide template (Supplementary Fig.~\ref{fig:s1}). Austin and Phoenix contained large connected sets of addition-eligible nodes, whereas the San Francisco panels contained extensive tracts with both addition and loss capacity. These visual differences describe available tract capacity and graph structure only; they do not measure service intensity or the social composition of a proposed change. For display, the San Francisco row shows the largest connected urban graph so that a small offshore component does not compress the main map. The complete node records remained in the source data and analysis.

Observed and representative alternatives also differed in location even though their gross added and lost areas and active change-component counts were identical (Supplementary Fig.~\ref{fig:s2}). Fourteen of 15 events had positive net area change, but 11 events included both additions and losses. Phoenix 2017--2020 was the only net contraction, with 54.423~km\(^2\) added and 105.560~km\(^2\) lost. This pairing illustrates why net growth does not identify the spatial allocation of turnover. The representative alternatives display candidate geometry near the multivariate proposal centre; they are neither closest-map reconstructions nor preferred policy designs.

\subsection{Matching was exact for gross area but heterogeneous for morphology}

\begin{figure}[p]
\centering
\includegraphics[width=\linewidth,height=0.69\textheight,keepaspectratio,trim=0 0 0 18,clip]{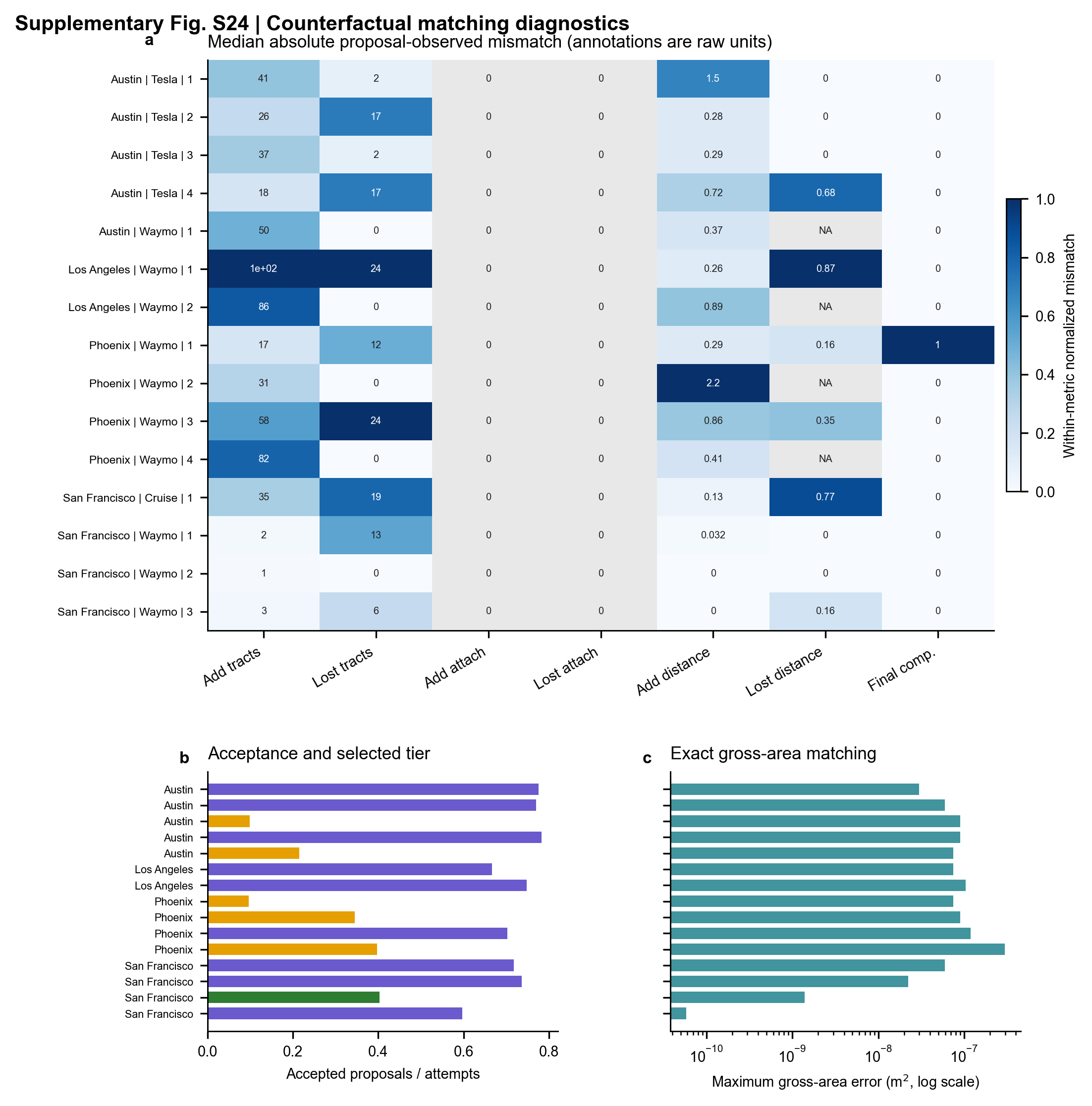}
\caption{\textbf{Spatial-proposal matching diagnostics.} \textbf{a}, Median absolute proposal--observed mismatch for changed-tract counts, attached components, mean graph distance and final components. Annotations give raw metric units; colour is normalized within each metric. \textbf{b}, Accepted proposals divided by total attempts, coloured by the geometry-only selected matching tier. \textbf{c}, Maximum absolute gross added or lost area error across proposals. Every event retained 1,000 proposals.}
\label{fig:s3}
\end{figure}

All 15 events reached 1,000 accepted formal proposals, yielding 15,000 event-level alternatives. The maximum absolute gross-area error across proposals was approximately \(4.2\times10^{-7}\)~m\(^2\), consistent with floating-point precision (Supplementary Fig.~\ref{fig:s3}c). Median absolute mismatches in added changed-tract count ranged from 1 to 102 tracts and those in lost changed-tract count ranged from 0 to 24 tracts (Supplementary Fig.~\ref{fig:s3}a). Added mean graph-distance mismatch ranged from 0 to 2.2 graph steps; the corresponding defined loss mismatch ranged from 0 to 0.87. Attached-component mismatches were zero across events, while the final-component mismatch was zero in 14 events and 1 in Phoenix Waymo 2017--2020.

Formal acceptance fractions ranged from 0.097 to 0.783 after pilot and generation attempts were combined (Supplementary Fig.~\ref{fig:s3}b). One event selected the strict tier, five selected moderate matching and nine selected topology-only matching. Exact area balance is therefore a strong property of the proposal set, but morphological closeness varies by event. The nine topology-only events motivate interpreting the distributions as tract-based spatial benchmarks rather than closely exchangeable operational boundaries.

\subsection{Event-level positions showed attribute-specific heterogeneity}

\begin{figure}[p]
\centering
\includegraphics[width=\linewidth,height=0.70\textheight,keepaspectratio,trim=0 0 0 18,clip]{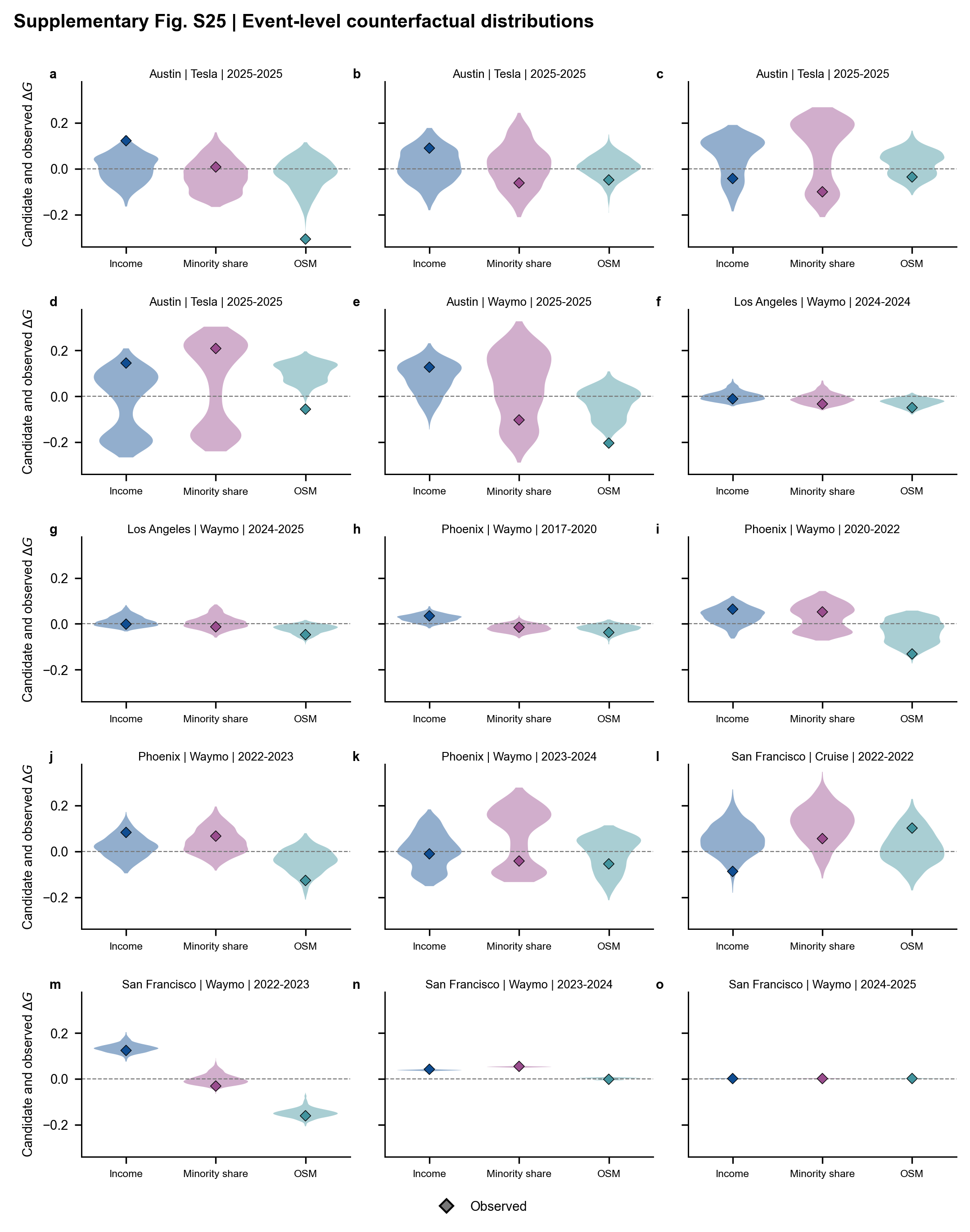}
\caption{\textbf{Event-level proposal distributions.} Violin distributions show 1,000 accepted proposal values of directional gap change, \(\dG\), for income, minority share and \OSM-based accessibility in each event. Diamonds show observed values and dashed lines mark zero. Violin width represents estimated density, not a confidence interval. These distributions are spatial benchmarks rather than causal null distributions.}
\label{fig:s4}
\end{figure}

The event-level \(\dG\) distributions varied in location and spread across cities, operators and attributes (Supplementary Fig.~\ref{fig:s4}). Observed values appeared at both high and low positions for income, while observed \OSM values were frequently below the centres of their event-specific distributions. The narrow distributions in some later Los Angeles and San Francisco events reflect their proposal sets and event geometry; violin width represents estimated density and is not a confidence interval.

\begin{figure}[p]
\centering
\includegraphics[width=\linewidth,height=0.70\textheight,keepaspectratio,trim=0 0 0 18,clip]{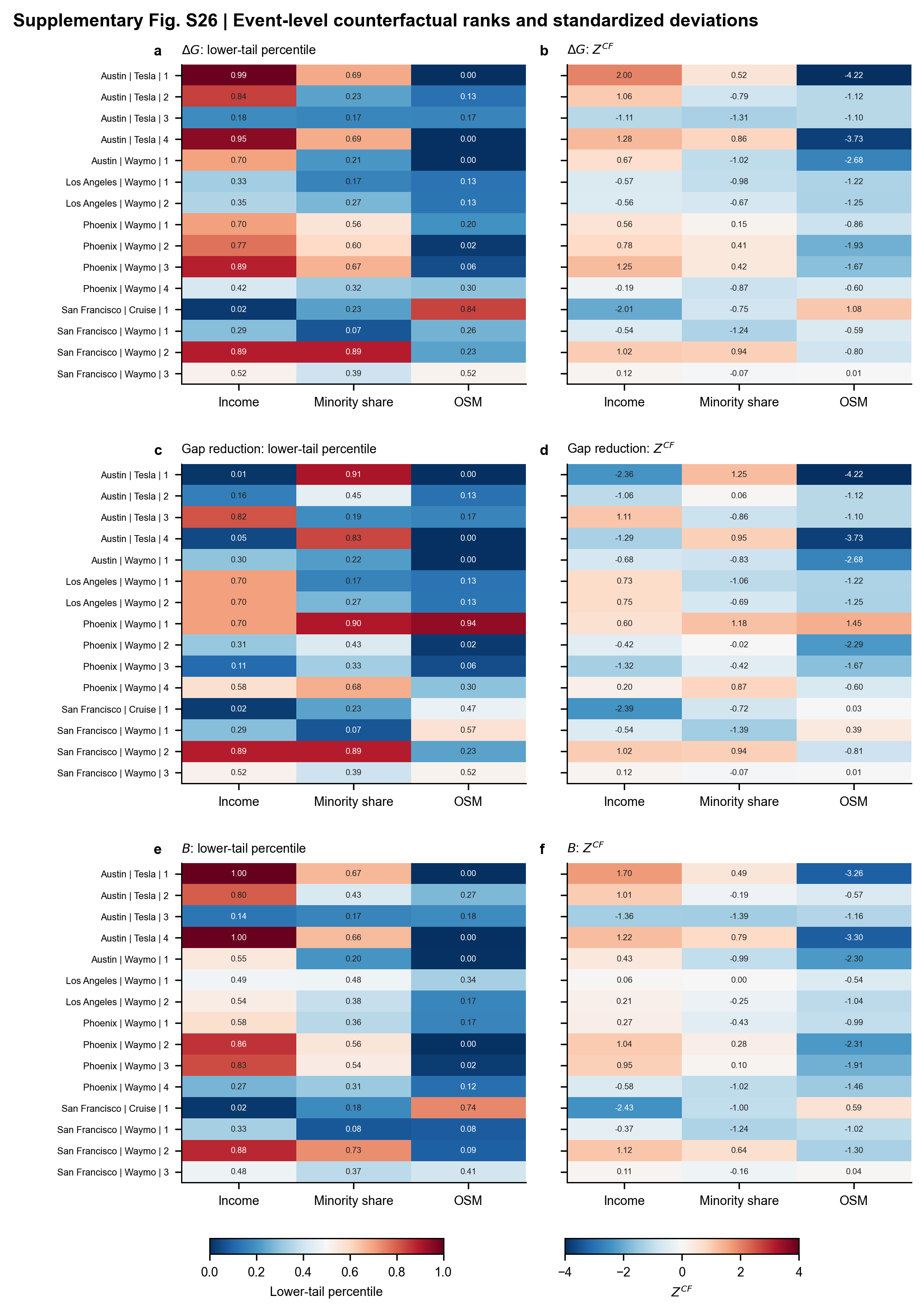}
\caption{\textbf{Event-level proposal ranks and standardized departures.} Left panels show add-one-corrected one-sided lower-tail empirical percentiles, and right panels show \(\ZCF\), for \(\dG\), absolute gap reduction \(I\) and marginal selection \(B\). Percentiles are descriptive ranks rather than conventional two-sided \(P\) values. Each cell uses 1,000 accepted proposals.}
\label{fig:s5}
\end{figure}

Supplementary Fig.~\ref{fig:s5} reports all 135 combinations of 15 events, three attributes and three outcomes. Using a lower-tail percentile of 0.05 only as a descriptive counting threshold, lower-tail positions occurred in 4 of 15 \OSM \(\dG\) results, 4 of 15 \OSM \(I\) results and 5 of 15 \OSM \(B\) results. The corresponding counts were 1, 3 and 1 for income and zero for all three minority-share outcomes. These counts show where lower-tail positions were concentrated in this archive, but they are not a family of independent hypothesis tests and no multiple-comparison adjustment was applied.

After equal-city aggregation, all three \OSM outcomes occupied the minimum reportable lower-tail position of 0.001 (Supplementary Table~\ref{tab:global}). Their standardized departures were \(-3.322\) for \(\dG\), \(-4.526\) for \(I\) and \(-4.484\) for \(B\). Income \(\dG\) was near the proposal centre (\(\ZCF=-0.051\)), whereas income \(I\) was lower than its proposal mean (\(-0.031\) versus \(-0.005\); percentile 0.033; \(\ZCF=-1.952\)). Minority-share standardized departures ranged from \(-1.552\) to \(-0.591\). The pattern identifies attribute-specific departures within the defined generator and does not indicate why the observed boundaries differed.

\subsection{Direction persisted across complete variants while magnitude changed}

\begin{figure}[p]
\centering
\includegraphics[width=\linewidth,height=0.68\textheight,keepaspectratio,trim=0 0 0 18,clip]{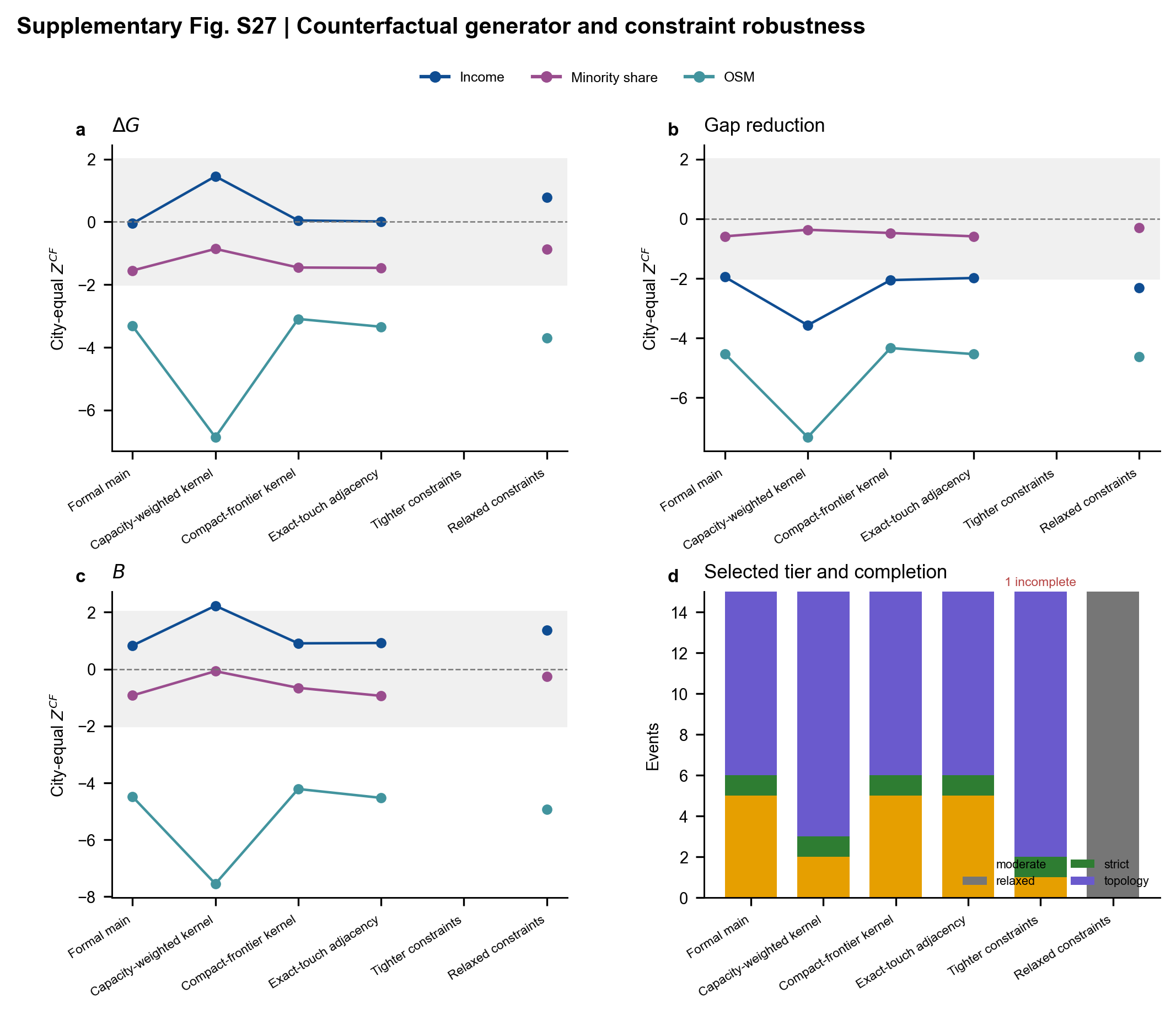}
\caption{\textbf{Proposal-generator and constraint robustness.} \textbf{a--c}, City-equal \(\ZCF\) under the formal analysis and five pre-specified outcome-blind variants: capacity-weighted and compact-frontier growth kernels, exact-touch adjacency, tighter constraints and relaxed constraints. \textbf{d}, Matching-tier selection and event completion by variant. The grey band marks \(-2\leq\ZCF\leq2\) as a visual reference rather than a decision threshold. Variant runs requested 250 proposals per event and required at least 200; the formal analysis used 1,000. The tighter variant did not produce a city-equal result because one event was incomplete.}
\label{fig:s6}
\end{figure}

Four outcome-blind sensitivity variants completed all 15 events (Supplementary Fig.~\ref{fig:s6}). Across capacity-weighted, compact-frontier, exact-touch and relaxed settings, \OSM \(\ZCF\) remained negative and ranged from \(-6.87\) to \(-3.10\) for \(\dG\), \(-7.33\) to \(-4.34\) for \(I\), and \(-7.55\) to \(-4.21\) for \(B\). Income \(I\) ranged from \(-3.57\) to \(-1.99\). The capacity-weighted kernel produced the largest-magnitude \OSM departures, showing that the estimated distance from the proposal centre depends on the generator even when direction persists.

The tighter variant completed 14 events but retained only 17 of the required 200 proposals for Austin Tesla 14 July--3 August 2025. Its city-equal result was left missing rather than calculated on a reduced event set (Supplementary Fig.~\ref{fig:s6}d). The grey band from \(-2\) to 2 is a visual reference, not a decision threshold. Taken together, the sensitivity results support a directional comparison across the four complete variants while preserving uncertainty about magnitude and operational interpretation.

\section{Supplementary Note}

\subsection{Interpretive boundaries}

The proposal distributions condition on a limited set of tract-based geometry properties. They do not represent the set of legally, technically or commercially feasible service territories. Tract adjacency does not encode the road network, and partial allocation of a terminal tract does not reconstruct unobserved within-tract boundary geometry. The archive records adjacent collected snapshots rather than a continuous deployment history, so intermediate boundary changes may be unobserved.

Mapped eligibility is also not realized access. Neither a lower-tail percentile nor a large negative \(\ZCF\) identifies vehicle availability, service quality, operator motive, discrimination or a causal effect of tract attributes. Adding the same \OSM outcome variable to proposal matching would condition the generator on the result being evaluated and was therefore avoided. Future robustness work could incorporate an independently defined, versioned road-network constraint, broader dynamic city coverage and alternative tract or spatial-unit definitions.

\clearpage
\section{Supplementary Figures}

\clearpage

\clearpage

\clearpage

\clearpage

\clearpage

